\documentclass[conference]{IEEEtran}
\IEEEoverridecommandlockouts            

\usepackage{amsmath,amsfonts,amssymb}
\usepackage{array}
\usepackage{graphicx}
\usepackage{booktabs}
\usepackage{textcomp}
\usepackage{url}
\usepackage{cite}
\usepackage{xcolor}
\usepackage{tikz}
\usepackage{comment}
\usetikzlibrary{arrows.meta,positioning,fit,calc}
\usepackage{pgfplots}
\pgfplotsset{compat=1.17}
\newcolumntype{L}[1]{>{\raggedright\arraybackslash}p{#1}}
\newcolumntype{C}[1]{>{\centering\arraybackslash}p{#1}}

\newcommand{\bth}{\boldsymbol{\theta}}
\newcommand{\by}{\mathbf{y}}
\newcommand{\bh}{\mathbf{h}}
\newcommand{\bJ}{\mathbf{J}}
\newcommand{\bF}{\mathbf{F}}
\newcommand{\bI}{\mathbf{I}}

\newcommand{\Pc}{\mathcal{P}}
\newcommand{\crb}{\mathrm{CRB}}
\newcommand{\bi}{\beta_{\mathrm{i}}}
\newcommand{\bb}{\beta_{\mathrm{b}}}
\newcommand{\Ei}{E_{\mathrm{i}}}
\newcommand{\Eb}{E_{\mathrm{b}}}
\newcommand{\mN}{\mathrm{n}}
\newcommand{\mS}{\mathrm{s}}
\newcommand{\mD}{\mathrm{d}}

\begin{document}

\title{Physics-Informed Identifiability Bounds for the Depth--Stiffness Confound in Robotic Palpation}

\author{Chayan Banerjee%
  \thanks{C. Banerjee is with the School of Electrical Engineering
  and Robotics, Queensland University of Technology (QUT), Brisbane,
  QLD, Australia (e-mail: c.banerjee@qut.edu.au).}%
  \thanks{This work has been submitted to the IEEE for possible
  publication. Copyright may be transferred without notice, after
  which this version may no longer be accessible.}}
  

\maketitle

\begin{abstract}
Robotic palpation must estimate both the depth and the stiffness of a subsurface inclusion, yet the two are inherently confounded; different depth--stiffness pairs produce nearly identical contact responses. We present a Fisher-information framework, built on a 2D linear-elastic finite-element model, that quantifies this confound per measurement channel and press configuration. A normal-force reading is rank one, so stacking presses at any number of locations never separates the pair, and displacement-only sensing cannot anchor the absolute stiffness scale. What decides separability is channel diversity, not press count; pairing the force reading with a surface displacement field shrinks the best achievable depth uncertainty by two orders of magnitude. A particle-filter estimator, cross-checked against a long-run Markov-chain reference, reproduces these bounds on noisy data. Identifiability is therefore set by what a probe measures, not how often it presses, and the per-channel bounds translate directly into a sensor specification for active palpation.
\end{abstract}

\begin{IEEEkeywords}
Medical robots and systems; force and tactile sensing;
calibration and identification; perception for medical robotics;
probability and statistical methods; contact modeling.
\end{IEEEkeywords}

\section{Introduction}
\label{sec:intro}

\IEEEPARstart{M}{anual} palpation is one of the oldest diagnostic tools in medicine. A clinician presses on soft tissue and infers the presence, location and stiffness of a hidden lump from the resistance it offers. Robotic palpation aims to reproduce
this skill in minimally invasive surgery and in screening, where
direct touch is limited ~\cite{konstantinova2014}. 
Reproducing it requires estimating both where a lump sits and how stiff it is ~\cite{krouskop1998}.

\begin{figure}[h!]
    \centering
    \includegraphics[width=0.7\linewidth]{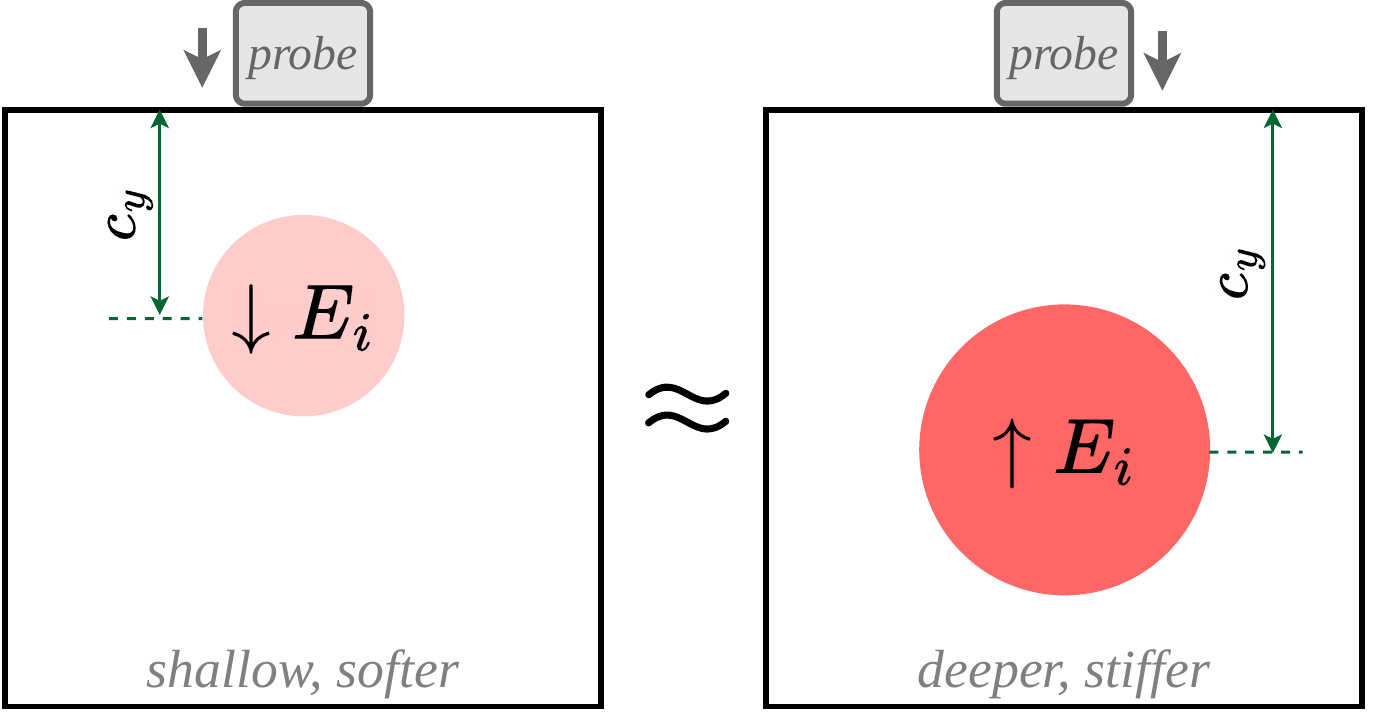}
      \caption{The depth--stiffness confound. A shallow,
  softer inclusion and a deeper, stiffer inclusion produce nearly identical
  force responses at a single probe, so force alone cannot tell them apart ($c_y$ and $\mathrm{E}_i$ represent the inclusion's depth and Young's modulus of the inclusion respectively).}
  \label{fig:confound}
\end{figure}

Yet estimating both depth and stiffness from contact measurements faces a fundamental challenge. A small, shallow and moderately
stiff inclusion and a larger, deeper and stiffer one can push back on the probe
in almost the same way (Fig.~\ref{fig:confound}). We call this the \emph{depth--stiffness confound}, and whether the available measurements can tell depth and stiffness apart is called \emph{identifiability}.

Prior work has dealt with this trade-off mainly by fixing one of the two quantities, by assuming homogeneous or layered tissue, or by learning a direct map from tactile images to parameters. 
They either fix one side of the confound, analyze bulk or lumped models without localized inclusion depth, or select probe locations without quantifying how depth and stiffness couple per channel~\cite{herzig2020,sathyanarayan2025,oddes2023}.
These choices are
practical, but they leave a basic question open: \emph{what must a single press measure to separate depth from stiffness?}

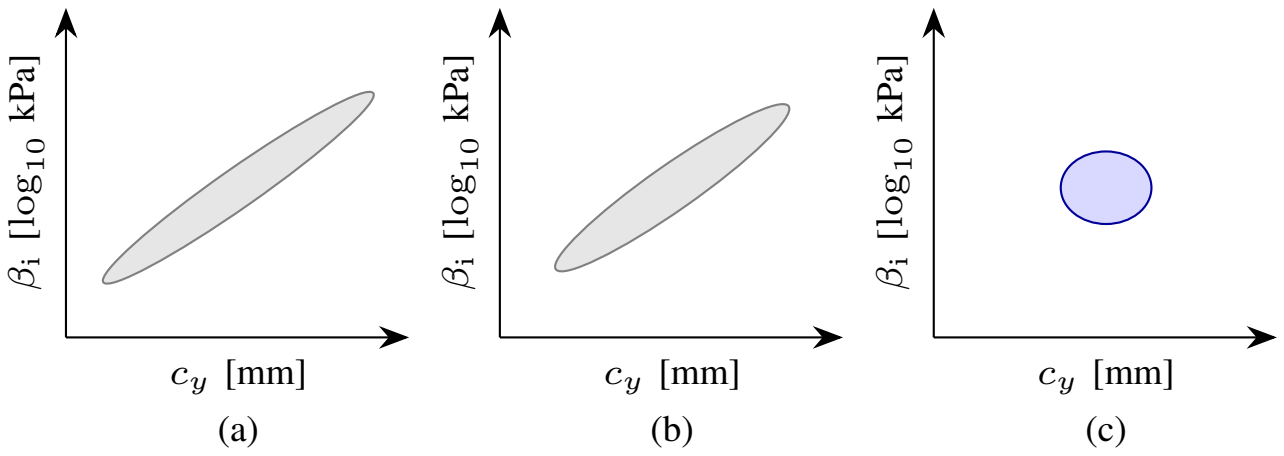
\begin{figure}[h!]
  \centering
  \begin{tikzpicture}[font=\small,>={Stealth[length=2mm]}]
    \begin{scope}
      \draw[->] (0,0)--(2.27,0);
      \draw[->] (0,0)--(0,2.18);
      \node[below,font=\scriptsize] at (1.14,-0.02) {$c_y$ [mm]};
      \node[rotate=90,above,font=\scriptsize] at (-0.02,1.09)
           {$\bi$ [$\log_{10}$ kPa]};
      \draw[rotate around={35:(1.14,0.99)}, fill=gray!20, draw=gray]
            (1.14,0.99) ellipse (1.09 and 0.13);
      \node[font=\scriptsize] at (1.14,-0.62) {(a)};
    \end{scope}
    \begin{scope}[xshift=2.87cm]
      \draw[->] (0,0)--(2.27,0);
      \draw[->] (0,0)--(0,2.18);
      \node[below,font=\scriptsize] at (1.14,-0.02) {$c_y$ [mm]};
      \node[rotate=90,above,font=\scriptsize] at (-0.02,1.09)
           {$\bi$ [$\log_{10}$ kPa]};
      \draw[rotate around={35:(1.14,0.99)}, fill=gray!20, draw=gray]
            (1.14,0.99) ellipse (0.94 and 0.15);
      \node[font=\scriptsize] at (1.14,-0.62) {(b)};
    \end{scope}
    \begin{scope}[xshift=5.74cm]
      \draw[->] (0,0)--(2.27,0);
      \draw[->] (0,0)--(0,2.18);
      \node[below,font=\scriptsize] at (1.14,-0.02) {$c_y$ [mm]};
      \node[rotate=90,above,font=\scriptsize] at (-0.02,1.09)
           {$\bi$ [$\log_{10}$ kPa]};
      \draw[fill=blue!15, draw=blue!60!black] (1.14,0.99) ellipse (0.30 and 0.24);
      \node[font=\scriptsize] at (1.14,-0.62) {(c)};
    \end{scope}
  \end{tikzpicture}
 \caption{What a press must measure (schematic); $c_y$ is inclusion depth, $\bi$ is log-scale stiffness. (a)~A single force press has nearly parallel sensitivities, leaving a $(c_y,\bi)$ ridge. (b)~Repeated normal-force presses stay collinear and cannot break it. (c)~Pairing force with surface displacement separates them for a compact estimate.}
  \label{fig:concept}
\end{figure}

A palpating robot can vary either where it presses (spatial diversity) or the direction it pushes (straight down, or sideways along the surface). We show that repeating normal-force presses, at any number of locations, never resolves the confound: every such press measures essentially the same depth–stiffness combination. Separating the pair requires a second, complementary channel, either shear force or a surface displacement field, which we establish within a unified Fisher-information framework (Fig.~\ref{fig:concept}).
Beyond sensor design, knowing which measurement channels make depth and stiffness identifiable is a prerequisite for active, physics-informed palpation: a scheduler cannot reward what it cannot distinguish, and a tissue model cannot be calibrated along a confounded direction.

\textbf{Our contributions:}
\begin{enumerate}
\item A Fisher identifiability framework for continuum palpation, with a scalar angle metric that scores how tightly each measurement channel separates depth from stiffness (zero: indistinguishable; $90^{\circ}$: fully separable).

\item A per-press rank analysis and press-count study
    built on this framework characterizing whether
    spatial or channel diversity is the binding
    requirement for separating depth from stiffness.

\item A particle-filter estimator benchmarked against a Markov-chain reference and a particle-count sweep, showing that the posterior spread tracks the Fisher prediction rather than filter error.
\end{enumerate}

To our knowledge, no prior work pairs Fisher identifiability bounds with Markov-chain-validated Bayesian inference to quantify per-channel depth--stiffness separability in robotic palpation.

\section{Related Work}
\label{sec:related}

Learning-based
tactile imaging maps dense tactile images to inclusion size, depth
and stiffness with a neural network, but gives no uncertainty
and assumes a dense sensor array~\cite{lee2015}. Pressing to several
indentation depths separates inclusion size from inclusion depth under
normal loading, but with stiffness fixed~\cite{palacio2020}.
Bayesian optimization over a Gaussian-process stiffness model localizes
and segments stiff inclusions on the tissue surface, but does not
estimate depth and stiffness jointly~\cite{yan2021}. Directional touch estimates depth from an
analytic geometric model, with no stiffness estimate or
uncertainty~\cite{hori2025}. Other work improves tactile
classification through action augmentation~\cite{scimeca2022} and self-supervised
learning~\cite{rimon2026more}, including tumor-depth
classification~\cite{dong2026fbg}. None of these
quantifies the depth--stiffness confound.

Bayesian palpation methods use information to choose measurements but do
not quantify per-channel identifiability. The closest methodological
relative is Herzig \emph{et al.}~\cite{herzig2020}, who combine
recursive Bayesian estimation of nodule position and depth with
likelihoods built offline from past probing trials or finite-element
simulations, adapting the probe's stiffness and sweep direction, with
nodule size and stiffness fixed. Bayesian-optimization search with an
OCT-based tactile probe~\cite{yue2025}, contact-regulated multi-finger
palpation~\cite{cheng2026}, ergodic surface
exploration~\cite{ergodic2026} and optimal experimental design driven
by an information criterion~\cite{eberleblick2024} also select
measurements. None quantifies how depth and stiffness information couple
per channel.

On the identifiability side, Sathyanarayan and
Abraham~\cite{sathyanarayan2025} maximize a contact-aware
Fisher-information measure to synthesize behaviours for learning object
parameters such as mass, friction, stiffness and damping, and shape;
their models have no subsurface inclusion, and they do not analyse how
pairs of parameters couple. Inverse finite-element studies of
homogeneous, bi-layer and anisotropic tissue find that force--indentation
data alone cannot identify several constitutive parameters without
surface displacement~\cite{oddes2023,fougeron2024,ashkenazi2025indentation}.
We isolate the same mechanism, but applied to the depth of a localised inclusion rather than the constitutive parameters of bulk tissue.
Peloquin and Elliott~\cite{peloquin2024global} show that such
non-identifiability is a property of the model--protocol pair and cannot
be removed by a better estimator; our press-count result shows the same
at the information level.

Displacement data carry a further, exact non-identifiability. In linear
elasticity, scaling every modulus equally leaves displacement fields
unchanged~\cite{barbone2002}, so displacement data alone identify only
stiffness contrast, not absolute modulus; force must supply the absolute
scale (Section~\ref{sec:framework}). Elastography uniqueness
results~\cite{barbone2004} assume the displacement field throughout the
tissue, whereas a palpating robot observes only the surface displacement.
Table~\ref{tab:related} positions this work.

\begin{table}[t]
\caption{Comparison with closely related work. Joint: depth and stiffness
estimated together (n/a: no inclusion). Channels: N normal force, D surface
displacement, SF shear force, S shear displacement, OCT optical-coherence-tomography
deformation. FE finite element; GP Gaussian process; FIM Fisher information
matrix; CRB Cram\'er--Rao bound; EZZB extended Ziv--Zakai bound.}
\label{tab:related}
\centering
\scriptsize
\setlength{\tabcolsep}{4pt}
\begin{tabular}{@{}l l c l l@{}}
\toprule
Ref. & Tissue model & \shortstack{Joint\\est.} & Channels & \shortstack[l]{Ident.\\analysis}\\
\midrule
\cite{lee2015}        & learned, neural network    & yes & tactile img & no \\
\cite{palacio2020}    & FE, inclusion              & no  & N             & no \\
\cite{yan2021}        & GP, stiffness map          & no  & N             & no \\
\cite{hori2025}       & analytic geometry          & no  & directional   & no \\
\cite{herzig2020}     & FE/empirical likelihood    & no  & N             & no \\
\cite{yue2025}        & GP, Bayesian optimization  & no  & OCT           & no \\
\cite{sathyanarayan2025} & rigid-body contact      & n/a & general       & FIM \\
\cite{oddes2023,fougeron2024} & FE, homogeneous, bi-layer & n/a & N $\pm$ D & yes \\
\midrule
\textbf{Ours}         & FE, inclusion              & yes & N,D,SF,S      & \shortstack[l]{FIM/CRB,\\angle, EZZB}\\
\bottomrule
\end{tabular}
\end{table}

\section{Problem Formulation}
\label{sec:problem}

\subsection{Scene and forward model}
We model the tissue as a 2D plane-strain block $\Omega$, 100\,mm wide and
100\,mm deep, containing one circular stiff inclusion that represents a lump
or nodule. The background tissue has Young's modulus $\Eb$ and Poisson ratio
the inclusion has modulus $\Ei$. Five unknown parameters
describe the scene:
\begin{equation}
  \bth = \left[c_x,\; c_y,\; r,\; \bb,\; \bi\right]^\top \in \Theta \subset \mathbb{R}^5,
  \label{eq:theta}
\end{equation}
where $(c_x, c_y)$ is the inclusion centre, $c_y$ is its depth below the
surface, $r$ is its radius, and $\beta = \log_{10} E$ is the stiffness on a logarithmic scale so that estimation errors are relative rather than absolute. Throughout, $\bth$ denotes this vector as the unknown to be estimated, $\boldsymbol{\theta}^\star$ a specific ground-truth scene, and $\hat{\bth}$ an estimate of it.
%
%
The tissue obeys static linear elasticity: given the
spatially varying Young's modulus $E(\mathbf{x};\bth)$
(equal to $\Ei$ inside the inclusion and $\Eb$ elsewhere)
and Poisson ratio $\nu=0.45$, we solve for the displacement
field $\mathbf{w}$ with a linear finite-element model on a
$64\times64$ bilinear quadrilateral (Q4) mesh 
\footnote{A custom JAX implementation of 2D linear elasticity on a structured Q4 mesh, chosen over a general-purpose FEM package for fast inner-loop solves and exact gradients through automatic differentiation; benchmarked against the analytical flat-punch Hertz solution to within 6\% median force error.},
%
with the
bottom boundary fixed and the sides free to move laterally. Indentations are
kept within a nominal strain of $10\%$, within the range where soft tissue
responds approximately linearly~\cite{krouskop1998}; because the measurements
scale with modulus (Section~\ref{sec:framework}), the information results do
not depend on the absolute stiffness values, only on the contrast between the
inclusion and the background.

\subsection{Measurement channels}
A measurement channel is a type of reading that a probe contact can
record. We index probe locations along the top surface
by $p_k$ ($k = 1, \dots, K$) and channels by a label $m$; a channel
maps the scene parameters $\bth$ and the probe location to a
measurement vector $\bh^m(\bth;\, p_k) \in \mathbb{R}^{d_m}$, where $d_m$ is the
number of features that channel records. We consider four channels: \newline
\noindent\textbf{Normal force} ($\mathrm{N}$): a rigid, frictionless flat punch of
half-width $a = 3$\,mm is pressed into the surface at $n_d = 10$ indentation
depths from zero to $\delta_{\max} = 2$\,mm, and the reaction force at each
depth is recorded ($d_{\mathrm{N}} = 10$).

\noindent\textbf{Surface displacement field} ($\mathrm{D}$): the same normal press,
additionally recording the vertical surface displacement at $20$ nodes around
the probe, as a digital-image-correlation sensor would
($d_{\mathrm{D}} = 20$)~\cite{oddes2023}.

\noindent\textbf{Shear force} ($\mathrm{SF}$): a rigid punch is displaced tangentially
and the integrated tangential reaction force is recorded ($d_\mathrm{SF} = 1$).

\noindent\textbf{Shear displacement} ($\mathrm{S}$): the same tangential load,
recording the top-surface tangential displacement field $u_x(x)$ as the raw values at the same surface nodes ($d_\mathrm{S}=20$).\newline
We refer to N and SF collectively as \emph{force channels} and to D and S as \emph{field channels}.

\subsection{Measurement model and matched relative noise}
Normal-force observations are recorded in log space,
\begin{equation}
  \by_k^\mN = \ln\bh^\mN(\bth; p_k) + \boldsymbol{\epsilon}_k^\mN,
  \quad \boldsymbol{\epsilon}_k^\mN \sim \mathcal{N}(\mathbf{0},
        \sigma_\mN^2 \bI),
  \quad \sigma_\mN = 0.05,
  \label{eq:meas}
\end{equation}
corresponding to multiplicative log-normal noise on force, so the
Fisher analysis of Section~\ref{sec:framework} is invariant to
absolute force scale. Displacement and shear channels use additive
Gaussian noise on standardised features ($\sigma_\mS = 0.15$).

Ground-truth scenes are drawn uniformly in
$c_x, c_y \in [20, 80]$\,mm (s.d.\ $17.3$\,mm), $r \in [5, 15]$\,mm,
$\bb \in [3.0, 4.0]$ ($\Eb \in [1, 10]$\,kPa), and contrast
$\rho \in [0.5, 1.5]$ ($\Ei/\Eb \in [3.2, 31.6]$), with
$\bi = \bb + \rho$; this induces a triangular scene prior on
$\bi \in [3.5, 5.5]$ (s.d.\ $0.408$ decades). For inference
(Section~\ref{sec:validation}), we use a flat (uniform box) prior
$p_0(\bth)$ over the same five-parameter support, so $\bi$ is
independent and uniform on $[3.5, 5.5]$ (s.d.\ $0.577$ decades).

Two comparison conventions recur below. A \emph{protocol}~$\Pc$ is a
set of (location, channel) pairs; \emph{matched relative SNR} fixes a
common per-feature noise level $\alpha$ across channels (with
$\alpha = 0.05$ for the Fisher comparison), while
\emph{matched-budget} protocols equalise the total measurement count
rather than the location count.

The posterior after the measurements in $\Pc$ is
\begin{equation}
  \pi_\Pc(\bth)  \;\propto\;
  \underbrace{p_0(\bth)}_{\substack{\text{prior}}}\;\;
  \!\!\prod_\Pc\!\! \;\;
  \underbrace{\mathcal{N}\!\left(\by_k^m;\, \bh^m(\bth;p_k),\, \Sigma_m\right)}_{\substack{\text{FEM-predicted observation likelihood}\\\text{at location } p_k \text{ in channel } m}}
  \label{eq:posterior}
\end{equation}
Both the information bounds (Section~\ref{sec:framework}) and the
estimator (Section~\ref{sec:validation}) derive from this distribution.

\section{Identifiability Branch: The Fisher- Information Framework}
\label{sec:framework}

\begin{figure}
    \centering
    \includegraphics[width=0.7\linewidth]{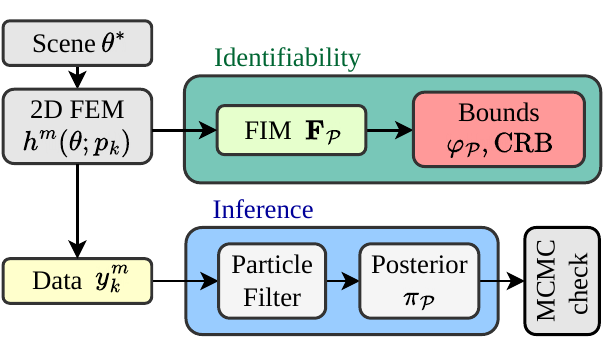}
    \caption{A scene $\theta^*$ feeds the 2D-FEM forward model. The identifiability branch computes Fisher bounds (CRB, depth–stiffness angle $\varphi_{\mathcal{P}}$): the best precision any estimator could achieve. The inference branch returns the posterior $\pi_\Pc$ from a particle filter on noisy data $\by_k^m$ and finally a Markov-chain reference validates the filter.}
    \label{fig:pipeline}
\end{figure}

Fig.~\ref{fig:pipeline} shows the two branches of our framework: the identifiability analysis of this section and the estimator of Section~\ref{sec:validation}.

\subsection{Fisher information and channel additivity}
The Fisher information matrix (FIM) measures how much a set of measurements tells us about the scene
parameters, and a near-singular FIM means the data cannot separate some
combination of the parameters. For a protocol
$\Pc$, the FIM $\bF_\Pc(\bth)$ is the sum over the protocol's independent
measurements,
\begin{equation}
\bF_\Pc(\bth) = \sum_{(k,m)\in\Pc} \bJ_k^m(\bth)^\top \Sigma_m^{-1} \bJ_k^m(\bth),
\label{eq:fim}
\end{equation}
where $\Sigma_m$ is the channel's noise covariance from~\eqref{eq:meas} and $\bJ_k^m(\bth) = \partial \bh^m(\bth;p_k)/\partial \bth \in \mathbb{R}^{d_m\times 5}$ is the Jacobian of one measurement, that is, how each of its outputs shifts as each of the five scene parameters is changed.
Because the sum runs over independent measurements, the information from two channels at the same locations simply adds up, $\bF_{\Pc_\mN \cup \Pc_\mD} = \bF_{\Pc_\mN} + \bF_{\Pc_\mD} \succeq \bF_{\Pc_\mN}$: adding a channel can never reduce information. Each term in this sum has the rank of its Jacobian $\mathbf{J}_k^m$; for the normal-force channel, $F(\boldsymbol{\theta};p) = k(\boldsymbol{\theta};p)\,\delta$, so the force channel's Jacobian at one location is exactly rank one — a single sensitivity direction $\partial_{\boldsymbol{\theta}} \log k$. 

\subsection{Cram\'er--Rao bound and the depth--stiffness angle}
For any unbiased estimator $\hat{\boldsymbol{\theta}}$ of the scene parameters, its covariance satisfies the Cramér–Rao bound (CRB) $\mathrm{Cov}(\hat{\boldsymbol{\theta}}) \succeq \mathbf{F}_\mathcal{P}^{-1}$. The marginal bounds on depth and inclusion stiffness are $\mathrm{CRB}_{c_y} = \sqrt{[\mathbf{F}_\mathcal{P}^{-1}]_{c_y c_y}}$ and $\mathrm{CRB}_{\beta_\mathrm{i}} = \sqrt{[\mathbf{F}_\mathcal{P}^{-1}]_{\beta_\mathrm{i}\beta_\mathrm{i}}}$, already accounting for the other four parameters being unknown. For the depth–stiffness pair we also report the joint $2\times2$ marginal bound (the corresponding block of $\mathbf{F}_\mathcal{P}^{-1}$, which accounts for the three nuisance parameters) as an independent check; $\varphi_\mathrm{marg}$ denotes the angle~\eqref{eq:angle} evaluated on this $2\times2$ marginal block, and $\varphi_\mathrm{cond}$ the conditional form of~\eqref{eq:angle}.
To score the confound directly we define the \textit{depth–stiffness angle}

\begin{equation}
\varphi_\mathcal{P} = \arccos \frac{|[\mathbf{F}_\mathcal{P}]_{c_y \beta_\mathrm{i}}|}{\sqrt{[\mathbf{F}_\mathcal{P}]_{c_y c_y}\,[\mathbf{F}_\mathcal{P}]_{\beta_\mathrm{i} \beta_\mathrm{i}}}} \in [0^\circ, 90^\circ].
\label{eq:angle}
\end{equation}

At $90^\circ$ the two are fully separable; at $0^\circ$ they are indistinguishable. The angle in~\eqref{eq:angle} is \emph{conditional} on the other three parameters, whereas the marginal CRB integrates over them: a channel can therefore show a wide conditional angle yet a singular marginal bound if the confound lies along a nuisance direction. We report both and treat the CRB as decisive.

The displacement channels illustrate this directly. Under linear elasticity, scaling all moduli by a common factor leaves every displacement field unchanged but scales every force by that factor~\cite{barbone2002}. A displacement-only channel therefore has a null direction in its FIM along $(\beta_\mathrm{b}, \beta_\mathrm{i})$: its marginal bound on $\beta_\mathrm{i}$ is infinite. A force channel removes the null direction because force carries the absolute scale. Neither alone suffices: force fixes the scale, a field resolves the shape.

\begin{figure}[t]
    \centering
    \includegraphics[width=0.7\linewidth]{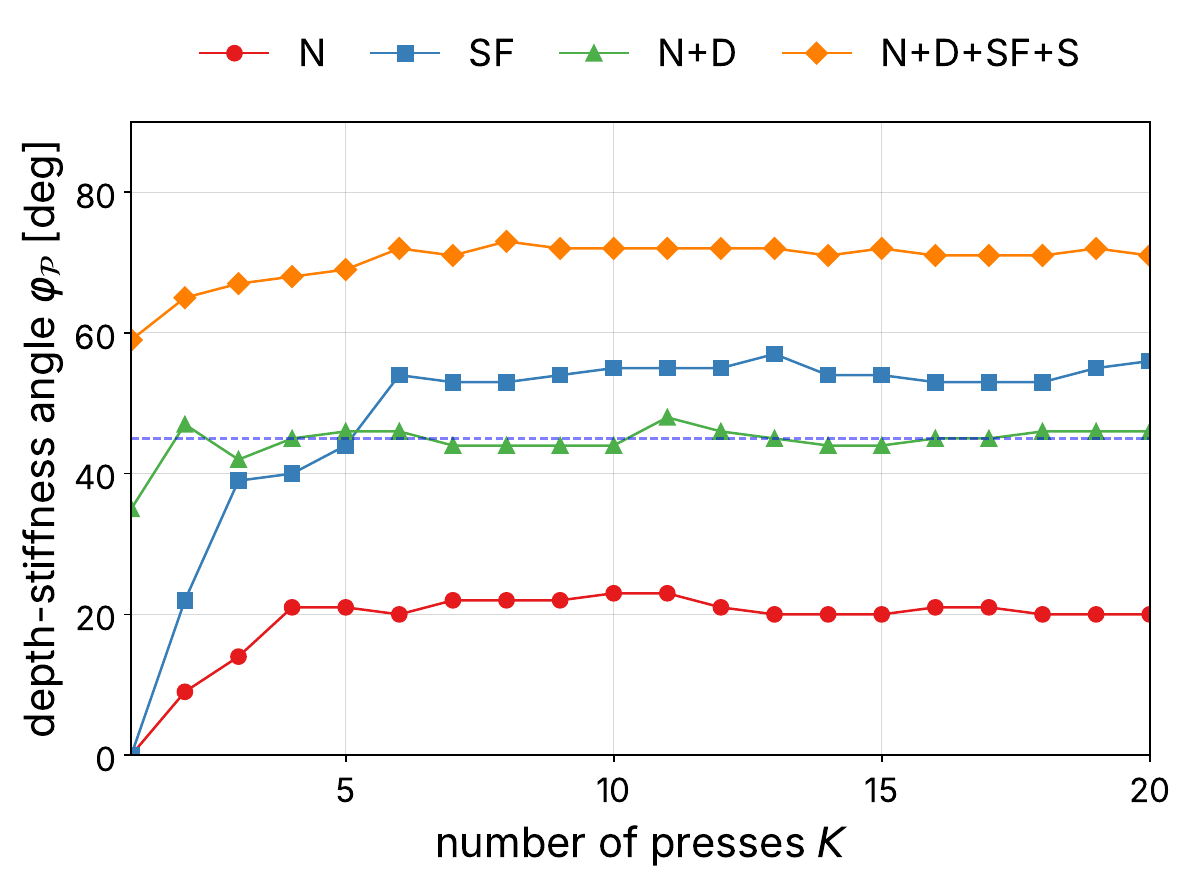}
    \caption{Median conditional depth--stiffness angle~\eqref{eq:angle} versus
  number of presses $K$, per channel (50 scenes, matched relative SNR). Dashed
  line: $45^\circ$. Normal force plateaus near $20^\circ$ and never becomes well
  conditioned at any count; channels that record a field open the angle within a
  few presses.}
    \label{fig:accum}
\end{figure}

\section{Inference Branch: Estimator and Markov-Chain Reference}
\label{sec:validation}

The estimator serves as a test instrument: it
checks whether the Fisher predictions hold on noisy data. From a sequence of
presses, a resample--move particle filter~\cite{chopin2002,gilks2001}
approximates the five-parameter posterior~\eqref{eq:posterior} using
$N_p = 512$ weighted candidate scenes. Probe locations are drawn uniformly at
random across the top surface (with a fixed edge margin) and never adapt to
the current belief, isolating the measurement channel from any active-sensing
policy.

To verify that wide posteriors reflect the channel rather than filter error, we benchmark against a long-run adaptive-Metropolis reference (converging to the exact posterior; $\ge 4$ chains, split-$\hat R < 1.01$ on $10$ scenes) and a particle sweep at $N_p \in \{512, 2048, 4096\}$.  Writing $s_j$ and $s_j^0$
for the posterior and prior standard deviations of parameter~$j$, the sweep
gives median depth spreads of $10.1$, $12.5$, and $12.7$\,mm. Thus
$N_p = 512$ under-disperses by roughly $20\%$, whereas the $2048 \to 4096$
shift is under $3\%$. Every paired comparison preserves its sign at $N_p = 2048$, so we report the 512-particle spreads as a conservative lower bound on posterior width.

If a channel leaves depth and stiffness confounded, $s_j$ should stay near the prior~$s_j^0$; if the bound is singular, the estimator should learn nothing.

\begin{table}[t]
\caption{Fisher channel comparison, 20 locations, matched SNR. "---": singular marginal bound. Ratios are per-scene medians vs.\ N.}
\label{tab:fisher}
\centering
\scriptsize
\setlength{\tabcolsep}{3pt}
\begin{tabular}{@{}lcccccc@{}}
\toprule
Channel & $\varphi_{\mathrm{cond}}$ & $\varphi_{\mathrm{marg}}$ & $\crb_{c_y}$ & $\crb_{\bi}$ & ratio $c_y$ & ratio $\bi$\\
N (Normal force)      & 20.0 & 10.3 & 65.17 & 49.05 & 1.000 & 1.000\\
S (Shear displacement)   & 69.8 & ---  & ---   & ---   & ---   & ---\\
D (Surface field)    & 45.9 & ---  & ---   & ---   & ---   & ---\\
SF (Shear force)      & 55.9 & 59.9 & 8.78  & 15.87 & 0.165 & 0.340\\
N$+$SF                & 52.1 & 68.6 & 2.27  & 3.36  & 0.043 & 0.090\\
\textbf{N$+$D  }               & \textbf{45.9} & \textbf{40.2} & \textbf{0.322 }& \textbf{0.196} &\textbf{ 0.006} & \textbf{0.005}\\
N$+$D$+$SF$+$S        & 71.3 & 57.5 & 0.083 & 0.081 & 0.002 & 0.002\\
\bottomrule
\end{tabular}
\end{table}

\section{Experimental Setup}
\label{sec:setup}

All data are synthetic. For each of 50 scenes $\boldsymbol{\theta}^\star$ drawn from the flat prior, the forward model produces noise-free measurements and Gaussian noise~\eqref{eq:meas} is added. Scenes are identical across protocols so all comparisons are paired, and each protocol is solved with three filter seeds per scene. Single-channel protocols use $K=20$ probe locations; the N+S protocol uses 20 locations with two channels (40 measurements), and matched-budget protocols use 40 locations. The Fisher comparison evaluates every channel at the same 20 locations at matched relative SNR, isolating channel content from placement.

The results follow the two branches of the framework: what the Fisher analysis predicts, and whether a practical estimator on noisy data confirms it.
We report centroid localization error, posterior standard deviations $s_{c_y}, s_{\beta_\mathrm{i}}$, and absolute errors $|e_{c_y}|, |e_{\beta_\mathrm{i}}|$. Paired comparisons use the two-sided Wilcoxon signed-rank test over scenes.

\section{Results}
\label{sec:results}

\paragraph{A single press is rank one}
A single normal-force press has exactly one non-zero singular value in its Jacobian, confirming the rank-one result of Section~\ref{sec:framework} i.e. one press measures one direction in parameter space. Adding the surface displacement field to the same press raises the rank to three, because the field captures the lateral response shape, not just its amplitude.


\paragraph{More presses do not separate depth from stiffness}
Repeating normal-force (N) presses does not separate depth from stiffness (Fig.~\ref{fig:accum}). For N, the conditional angle plateaus near $20^\circ$, never crossing the $45^\circ$ well-conditioned threshold at any count up to twenty, and the marginal angle stays near $10^\circ$, with the depth bound at 65\,mm, above the 17.3\,mm prior, at $K=20$ (Table~\ref{tab:fisher}). N presses are collinear, stacking them refines nuisance parameters but adds no new direction in the $(c_y,\beta_\mathrm{i})$ plane, and uniform and clustered schedules reach the same low angle.

\paragraph{Channels that record a field behave differently} Adding the surface field (N$+$D) lifts the angle above $45^\circ$ within a few presses. Once the channel can separate the pair, spatial diversity starts to matter: for N+D, spreading the presses out rather than repeating them widens the conditional angle from $18^\circ$ to $47^\circ$. What the probe measures matters more than how often it presses.

\begin{figure}[t]
    \centering
    \includegraphics[width=0.9\linewidth]{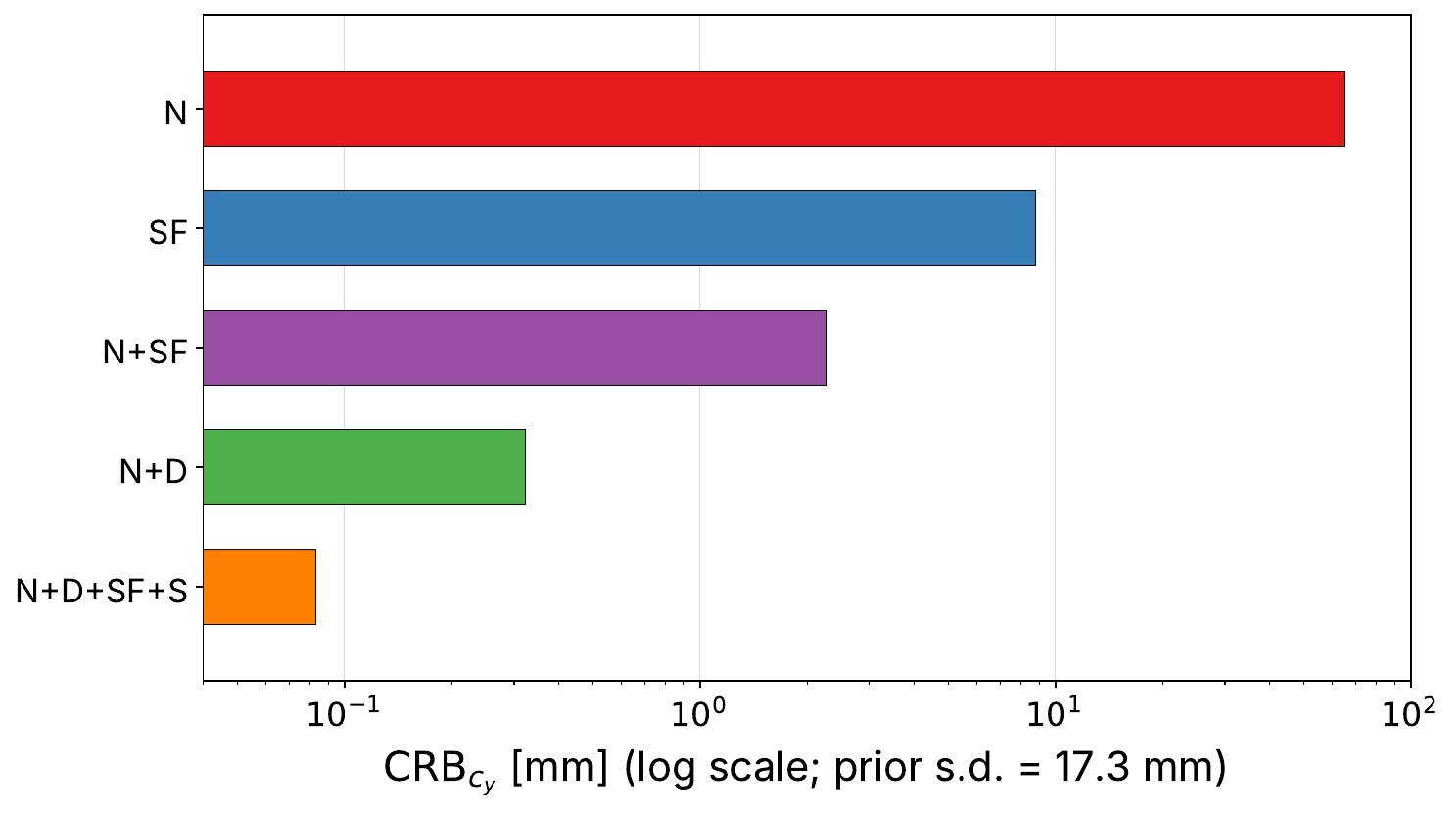}
    \caption{Median depth bound per channel (log scale). Normal force alone sits
  \emph{above} the prior s.d., pairing a force channel with a field channel: N$+$D, and N$+$D$+$SF$+$S drops the bound by two orders of magnitude. Displacement-only
  channels are omitted: their marginal bound is singular (scale-blind).}
    \label{fig:crbratio}
\end{figure}

\paragraph{Channel diversity breaks the confound}
\label{sec:res-modes}
Table~\ref{tab:fisher} and Fig.~\ref{fig:crbratio} compare the channels at the same 20 locations and matched relative SNR. Normal force alone leaves the pair weakly identified (depth bound above the prior; stiffness bound far wider than the 0.577-decade prior). The two displacement-only channels have a \emph{singular} marginal bound, they cannot resolve the absolute modulus scale, confirming the null space of Section~\ref{sec:framework} numerically~\cite{barbone2002}. A second force direction breaks the confound on its own: shear force alone (SF) and normal force paired with it (N$+$SF) both reach a finite marginal bound and a conditional angle above $45^\circ$ (Table~\ref{tab:fisher}), since shear adds a sensitivity direction that normal presses lack. What this does not buy is precision: N$+$SF leaves the depth bound at 2.3\,mm.

Pairing normal force with the surface displacement field (N$+$D) goes further, collapsing both bounds by two orders of magnitude, where force supplies the scale and the field supplies the shape. The ordering is monotone in channel content, holds for clinically reported contrasts~\cite{samani2007elastic} ($\rho\le1.1$: N$+$D 0.55\,mm), and is robust to mesh refinement and finite-difference step ($<$10\% median change). The Extended Ziv–Zakai bound \cite{bell1997} reproduces the channel ordering ($c_y = 5.8$ mm for N+D against the $17.3$ mm prior); it exceeds the local CRB in Table~\ref{tab:fisher} by design, and a narrower prior or a sequential schedule would tighten it toward the CRB. A profile-likelihood check confirms the local approximation is accurate for N+D (ratio 1.17) and correctly prior-dominated for normal force.

\paragraph{The confound is a measurement limit, not an algorithm limit}
A wide posterior has two possible causes: the channel carries little information, or the estimator fails to find it. A long-run Markov-chain reference,
which converges to the exact posterior, separates the two. On ten tested scenes the filter matches that reference within $1.03\times$ on
depth and $1.15\times$ on stiffness.

\begin{table}[t]
\caption{Particle-filter results (medians). $p$: paired Wilcoxon vs.\ N@20, CoM: centroid localization error; ESS: effective sample size.}
\label{tab:pf}
\centering
\footnotesize
\setlength{\tabcolsep}{3pt}
\begin{tabular}{@{}lccccc@{}}
\toprule
Protocol & Meas. & CoM [mm] & $s_{c_y}$ [mm] & ESS & $p$ vs N@20\\
\midrule
Prior only           & 0  & 22.41 & --   & --  & --\\
N@20          & 20 & 8.93  & 10.1 & 276 & --\\
S@20      & 20 & 22.61 & 17.3 & 495 & $3.4{\times}10^{-8}$\\
N+S@20        & 40 & 8.21  & 9.9  & 271 & $0.83$\\
N@40          & 40 & 7.86  & 8.8  & 266 & $0.70$\\
S@40      & 40 & 23.71 & 17.3 & 477 & $1.2{\times}10^{-8}$\\
\bottomrule
\end{tabular}
\end{table}

\paragraph{Inference reproduces the channel ranking}
Table~\ref{tab:pf} confirms the Fisher prediction that a scale-blind channel adds no information to normal force. At 20 locations the N+S protocol (normal $+$ shear-displacement) is statistically indistinguishable from normal alone ($p = 0.83$), and doubling the normal budget to 40 presses does not significantly help ($p = 0.70$).

Shear-displacement presses do no better than taking no measurement: they lose to normal force and their posterior never leaves the prior, the high effective sample size just means the weights stay flat. At a matched 40-press budget, normal force gives a tighter posterior and a smaller depth error; the stiffness error ties, because neither channel alone fixes the absolute modulus.

\paragraph{Force alone cannot see the confound}
A normal-force (N) probe can fit the force data well and still place the inclusion at the wrong depth. A search for the best-fitting scene, restarted from many starting points, finds nothing that fits better than the true scene on any of the 50 scenes, so the estimator is not getting stuck; the limit lies in the data. When the modulus is fixed at the wrong value and depth alone is estimated \cite{herzig2020}, the recovered depth shifts by 4 to 5\,mm for every half-decade of stiffness error, while the fit to the force data barely changes ($15.8$ at the true scene against $18.5$ half a decade away). Normal force cannot tell these scenes apart; what is missing is a second channel carrying the stiffness scale, not a better estimator.

\paragraph{The N+D ranking survives model mismatch}
Using one model both to generate and to invert the data (an inverse crime) can make a channel look more identifiable than it really is. We test the N+D result against this by generating the ground truth on a finer $128{\times}128$ mesh with an elliptical inclusion, then inverting with our standard $64{\times}64$ circular model. Over 10 scenes the N+D depth spread grows only 15\%, from 1.94 to 2.22\,mm, still far inside the 17.3\,mm prior. No paired Wilcoxon test is significant, and the normal-force result does not worsen. The channel ordering in Tables~\ref{tab:fisher} and ~\ref{tab:pf} comes from what each probe measures, not from the model used to invert it.

\begin{figure}[h!]
  \centering
  \includegraphics[width=1\linewidth]{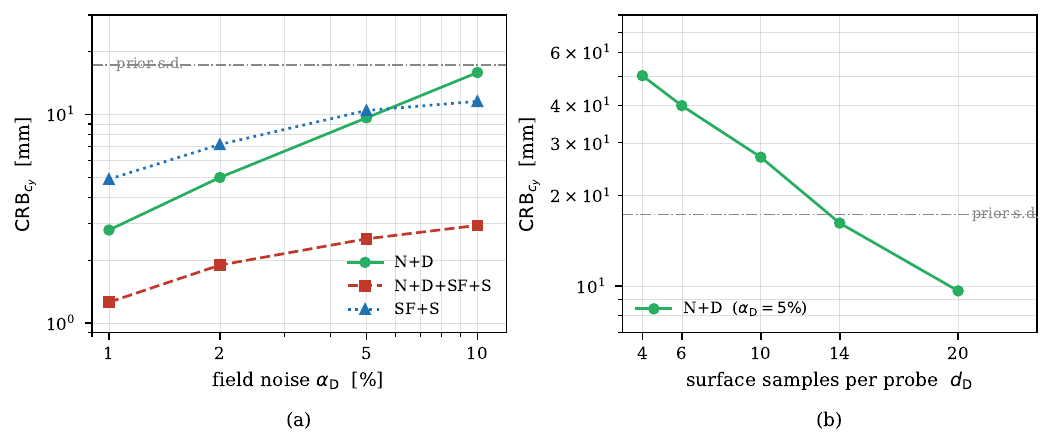}
  \caption{Sensor specification for the field channel. CRB
(median over 50 scenes) against (a) field-sensor noise $\alpha_\mathrm{D}$, for N+D, SF+S and N+D+SF+S, and (b) surface-sample count $d_\mathrm{D}$ for
N+D (force noise fixed, $\alpha_\mathrm{N}=0.05$). }
  \label{fig:sensorspec}
\end{figure}

\paragraph{A modest field sensor realises the gain}
\label{sec:res-sensorspec}
The N$+$D bound assumes a particular surface-displacement sensor. To make that assumption concrete, we sweep two of its properties at the Fisher level (Fig.~\ref{fig:sensorspec}) and read off the specification a probe would need. The left panel varies field-channel noise $\alpha_\mathrm{D}$ (force noise held at $\alpha_\mathrm{N}=0.05$): the N$+$D depth bound rises monotonically with $\alpha_\mathrm{D}$ and crosses the 17.3\,mm prior only above $\sim 10\%$, while pairing with shear force (N$+$D$+$SF$+$S) stays below 3\,mm throughout, because it carries an independent scale anchor. The right panel thins the surface field from 20 nodes to 4 at $\alpha_\mathrm{D}=0.05$. The depth bound rises from 9.6 to 50\,mm and the marginal angle drops from $40^\circ$ to $15^\circ$. A field sensor with roughly 5\% noise and at least 10--14 samples around the probe therefore keeps the N+D depth bound well below the $17.3\,$mm prior, within a modest tactile-skin budget.

\section{Conclusion}
\label{sec:conclusion}

We introduced a Fisher-information framework for the depth–stiffness confound in robotic palpation, paired with a Markov-chain-validated particle filter. Across 50 simulated scenes, identifiability is set by \emph{what} a probe measures, not by press count: normal force is rank one per press and stacking it never separates the pair, while displacement-only sensing is scale-blind. Breaking the confound requires pairing a scale-bearing force channel with a shape-resolving surface displacement field (N$+$D), which shrinks the depth bound by two orders of magnitude; only then does spatial placement become an effective lever on precision. Because the filter matches the exact posterior within $1.15\times$, residual uncertainty belongs to the channel rather than the algorithm.

This study is limited to synthetic 2D linear-elastic scenes, though the N+D result is robust to mesh refinement and inclusion-shape mismatch. Future work will carry the surface-field channel through
full Bayesian inference, extend to 3D hyperelastic tissue, use these
bounds as an objective for active
palpation~\cite{herzig2020,eberleblick2024}, and validate the resulting
probe specifications on physical phantoms.

\bibliographystyle{IEEEtran}
\bibliography{references}

\end{document}